\documentclass{midl}

\usepackage{float}
\usepackage{placeins}
\usepackage[T1]{fontenc}
\jmlrvolume{-- Under Review}
\jmlryear{2027}
\jmlrworkshop{Full Paper -- MIDL 2027 submission}
\editors{Under Review for MIDL 2027}

\title[LapDiGS]
{LapDiGS: Real-Time Anatomy-Consistent Laparoscopic Simulation via Video Diffusion and Relightable Gaussian Splatting}

\midlauthor{
\Name{Xuanwei Chang} \Email{xuanwei.chang@vanderbilt.edu}\\
\addr Department of Electrical and Computer Engineering, Vanderbilt University
\AND
\Name{Fangjie Li} \Email{fangjie.li@vanderbilt.edu}\\
\addr Department of Biomedical Engineering, Vanderbilt University
\AND
\Name{Ayberk Acar} \Email{ayberk.acar@vanderbilt.edu}\\
\addr Department of Computer Science, Vanderbilt University
\AND
\Name{Jie Ying Wu} \Email{jieying.wu@vanderbilt.edu}\\
\addr Department of Computer Science, Vanderbilt University
}

\begin{document}
\raggedbottom
\maketitle

\begin{abstract}
Generating training data through surgical simulation provides an alternative to collecting data from real laparoscopic procedures. However, the visual domain gap between simulated and real surgical scenes limits the use of synthetic data for robotic learning. Existing image and video translation methods can improve visual realism, but maintaining temporal and geometric consistency while enabling real-time interaction remains challenging. In this work, we propose a sim-to-real framework that uses video diffusion for appearance initialization and Gaussian Splatting for real-time laparoscopic rendering. We adapt a video diffusion model to real laparoscopic videos and introduce four control branches for depth, edge, optical flow, and semantic segmentation. The generated multi-view observations are used to jointly optimize tissue-specific Gaussian representations, material properties, and illumination parameters. By binding Gaussians to the simulator meshes, the learned tissue appearance follows tissue deformation and changes in illumination without repeated diffusion inference. Our method improves the visual realism of the original simulator output and achieves the highest long-term point tracking accuracy among the seven evaluated methods. After 48 frames, 84.97\% of continuously visible points are tracked within 3 pixels of their ground-truth positions on average (Percentage of Correct Keypoints, PCK@3px). When our rendered images are used as input to COLMAP, a 3D reconstruction tool, the reconstructed point cloud has the lowest Chamfer distance to the ground truth anatomical surface. Our framework enables real-time interactive simulation at 17.57 and 30.28 frames per second (FPS) using one and four NVIDIA RTX A6000 GPUs, respectively. This framework provides a simulation environment for robotic learning with realistic visual observations and access to geometric ground truth. Our code will be made publicly available upon acceptance.
\end{abstract}

\begin{keywords}
Laparoscopic Simulation, Sim-to-Real, Video Diffusion,
Gaussian Splatting, Real-Time Rendering
\end{keywords}

\section{Introduction}
Learning-based robotic algorithms for laparoscopic surgery require diverse training data capturing instrument motion, tissue deformation, and instrument-tissue interactions. Collecting such data from real procedures is challenging due to safety concerns, limited clinical access, and difficulties in obtaining geometric ground truth~\cite{medicalrobotautonomy,simuscope}. Surgical simulators such as LapGym~\cite{lapgym} provide an alternative through controlled interactions and ground-truth annotations. However, discrepancies in tissue textures and illumination between simulated and real surgical scenes limit the generalizability of vision-based models trained on synthetic data~\cite{simuscope,medicalrobotautonomy}. Beyond improving visual realism, real-time rendering allows robotic agents to receive updated visual observations in response to their actions, which is important for reinforcement learning and interactive imitation learning~\cite{lapgym,dagger}. It also supports interactive surgeon training.

Diffusion-based approaches have been explored to improve the visual realism of surgical simulation through image translation~\cite{simuscope} and video generation~\cite{endora}. Recent video generation methods, such as SurgSora~\cite{surgsora} and Surg-UniWorld~\cite{surguniworld}, provide additional control over the appearance, structure, and motion of the generated videos. However, maintaining long-term temporal consistency while accurately following simulator-driven tissue deformation and camera motion remains challenging. Moreover, the computational cost of diffusion inference and the non-causal nature of many video generation models limit their applicability to real-time interactive simulation~\cite{causvid}.

Complementary to image- and video-based translation methods, 3D Gaussian Splatting (3DGS)~\cite{3dgs} enables real-time novel-view rendering through explicit scene representations optimized from multi-view observations. Recent studies have extended 3DGS to deformable surgical scene reconstruction~\cite{endogaussian,endo4dgs,surgicalgaussian} and physically based relighting for endoscopic imaging~\cite{prendo}. Beyond scene reconstruction, Mani-GS~\cite{manigs} and MaGS~\cite{mags} enable 3D Gaussian manipulation through mesh binding, while other works integrate Gaussian representations into physics-based robotic simulators~\cite{splatsim,robogsim}. However, these approaches predominantly acquire realistic appearance through reconstruction of existing real-world scenes. Their direct application to surgical sim-to-real rendering is therefore limited, as realistic image observations corresponding to the simulated anatomy are generally unavailable.

In this work, we propose a sim-to-real rendering framework for interactive laparoscopic surgical simulation that enables realistic and spatiotemporally consistent rendering at interactive rates. The framework decouples appearance generation from online rendering by combining controllable video diffusion with relightable, mesh-bound Gaussian Splatting. In an offline initialization stage, we generate realistic multi-view observations conditioned on the geometry and motion of the simulated scene and use them to optimize tissue-specific Gaussian representations and material properties. During simulation, the optimized Gaussian representations follow simulator-driven tissue deformation and are dynamically relit according to the current geometry and illumination. This allows realistic visual observations to be rendered directly from the current simulation state, maintaining consistency with the underlying tissue motion without requiring repeated diffusion inference or predefined interaction trajectories.

\section{Methodology}
\label{sec:method}

\subsection{Framework Overview}
\label{sec:overview}

Our framework consists of two stages, as illustrated in Figure 1. During offline scene appearance initialization, realistic multi-view observations are generated by conditioning video diffusion on the simulated geometry and motion (Stage 1a) and used to optimize Gaussian representations bound to the anatomical meshes (Stage 1b). During online interaction and rendering (Stage 2), the optimized representations follow simulator-driven tissue deformation and are rendered under dynamic illumination.

\begin{figure}[!htbp]
    \floatconts
    {fig:pipeline}
    {\caption{Overview of the proposed two-stage pipeline.}}
    {\includegraphics[width=\linewidth]{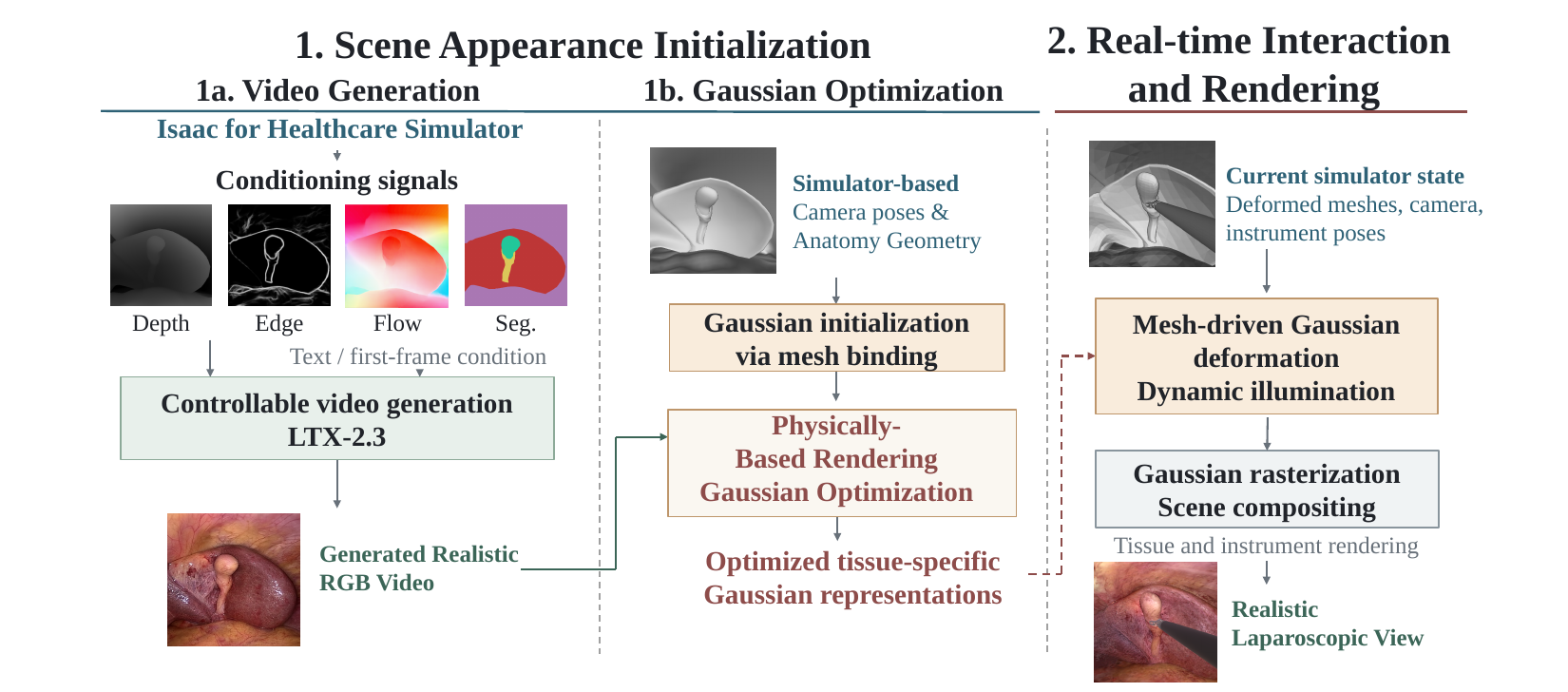}}
\end{figure}

\subsection{Surgical Simulation}
\label{sec:simulation}
We use NVIDIA Isaac for Healthcare~\cite{isaachealthcare}  to simulate a laparoscopic environment containing the liver, gallbladder, surrounding fatty tissue, and abdominal wall. It models tissue deformation induced by instrument interaction and respiratory motion using extended position-based dynamics (XPBD). The simulator provides synchronized RGB images, depth maps, segmentation masks, and camera parameters.

\subsection{Stage 1. Scene Appearance Initialization}
\subsubsection{Controllable Video Generation}
\label{sec:video_generation}

\begin{figure}[!htbp]
    \centering
    \includegraphics[width=\linewidth]{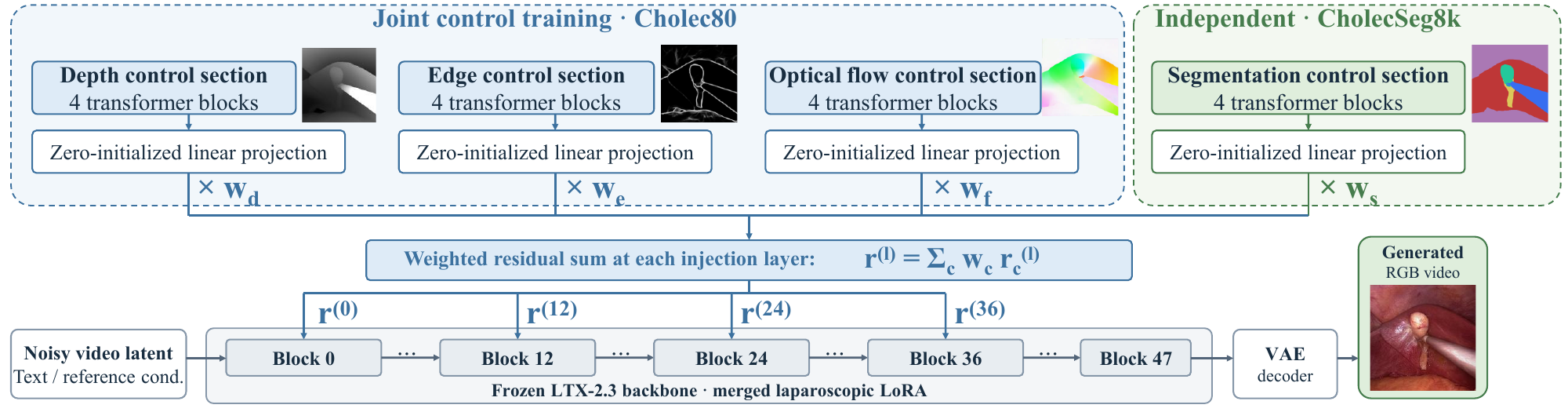}
    \caption{Controllable video generation.
    Architecture of the multi-condition LTX model.
    $w_c$ denotes the conditioning weight of modality $c$,
    and $r_c^{(l)}$ denotes its projected control residual
    at injection layer $l$.
    Optical flow is visualized using color coding.}
    \label{fig:ltx_architecture}
\end{figure}

Although our framework is agnostic to the video generation backbone, we adapt LTX-2.3~\cite{ltx23} to support  surgical video generation with multiple conditioning modalities, as illustrated in \figureref{fig:ltx_architecture}.

\paragraph{Training.}
The pretrained model is first adapted to real laparoscopic videos from Cholec80 ~\cite{cholec80} using low-rank adaptation (LoRA)~\cite{lora}. The trained LoRA weights are then merged into the backbone, which remains frozen during subsequent control training. Four trainable control sections are introduced for depth, edge, optical flow, and semantic segmentation. Each section consists of four transformer blocks initialized from the pretrained backbone and receives its corresponding conditioning signal and shared backbone features. The resulting control residuals are projected through zero-initialized linear layers, weighted, and injected into the backbone.

\paragraph{Inference.}
During inference, depth maps and segmentation masks are obtained directly from the simulator, while edge maps and optical flow are extracted from the simulator RGB frames using pretrained HED~\cite{hed} and RAFT~\cite{raft}, respectively, without further training. All four trained control sections are applied simultaneously. To generate a realistic video for Gaussian optimization, we sample a multi-view exploration around the anatomical structures in the simulator.

\subsubsection{Relightable Mesh-bound Gaussian Splatting Optimization}
\label{sec:illumination}
\begin{figure}[!htbp]
    \centering
    \includegraphics[width=\linewidth]{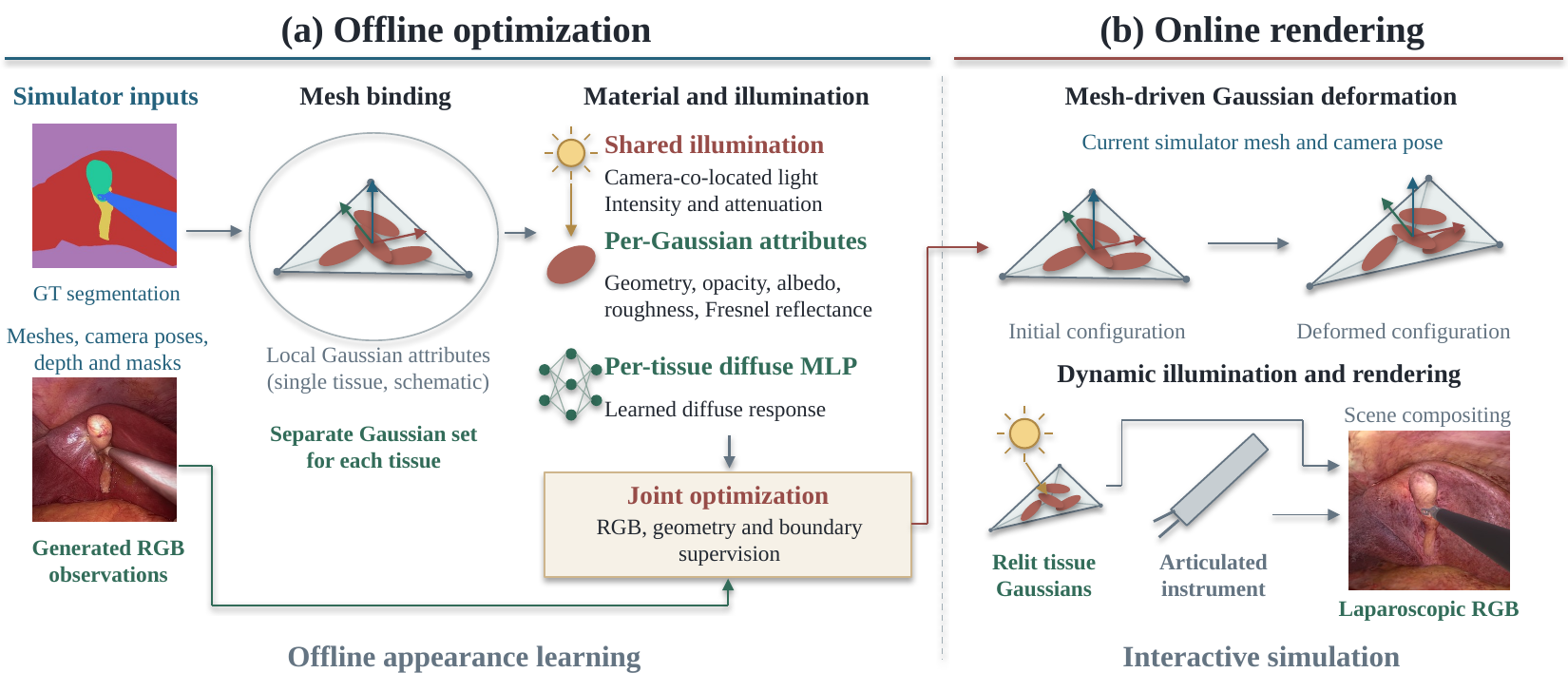}
    \caption{Overview of relightable mesh-bound Gaussian Splatting.
(a) Offline optimization of tissue appearance and illumination.
(b) Online rendering under tissue deformation and dynamic illumination.}
    \label{fig:gs_framework}
\end{figure}

Given the generated RGB observations and anatomical meshes, we optimize anatomy-specific Gaussian representations (Figure~\ref{fig:gs_framework}). We adapt Gaussian Splatting through mesh binding to constrain geometry and accommodate tissue deformation, following Mani-GS~\cite{manigs}, and physically based relighting for dynamic endoscopic illumination, following PR-ENDO~\cite{prendo}.

\paragraph{Offline Optimization.}

We initialize and bind Gaussians to mesh triangles using barycentric coordinates. Following Mani-GS~\cite{manigs}, each Gaussian is parameterized by learnable local, instead of global, position, rotation, and scale offsets relative to its associated triangle, accommodating any geometric discrepancies in the generated observations. These local transformations remain fixed after optimization, allowing the Gaussians to follow simulator-driven mesh deformation.

Following PR-ENDO~\cite{prendo}, each Gaussian is associated with material attributes, including albedo, roughness, and Fresnel reflectance. Endoscopic illumination is modeled as a white point light source co-located with the camera, with learnable intensity and distance-dependent attenuation parameters. The rendered color of each Gaussian combines a diffuse component modeled by a learnable MLP and a specular component computed using a physically based reflectance model.

The Gaussian attributes, diffuse MLPs, and illumination parameters are jointly optimized through differentiable rendering, inspired by PR-ENDO~\cite{prendo}, with two adaptations for interactive surgical simulation. First, we optimize separate Gaussian representations and diffuse MLPs for individual anatomical structures to account for tissue-specific appearance, while maintaining shared illumination parameters.

Second, to recover the appearance of occluded surfaces that may become visible during tissue manipulation, we generate additional RGB observations with occluding structures removed from the simulator. These observations are used to optimize the local surface appearance in previously occluded regions while keeping the remaining optimized parameters fixed.

\subsection{Real-Time Interaction and Rendering}
During simulation, Gaussian transformations are updated according to the deformation of their associated mesh triangles. Tissue appearance is rendered using the optimized Gaussian attributes and physically based illumination model. Surgical instruments are rendered separately using their meshes and predefined materials, and composited with the Gaussian-rendered anatomy to produce the final laparoscopic frames.

\subsection{Experiments}
\label{sec:experiments}

We conduct two experiments to evaluate visual realism and motion consistency during tissue manipulation, and downstream 3D reconstruction, respectively. We also compare runtime across methods.

\subsubsection{Training Data and Baselines}
\label{sec:experimental_setup}

We use Cholec80~\cite{cholec80} for training the LTX video diffusion model and divide it at the surgery level into 60 training, 10 validation, and 10 test videos. CholecSeg8k~\cite{cholecseg8k} is used exclusively for segmentation control training, using only annotations from surgeries in the Cholec80 training split.  Details of video diffusion training, surgical simulation, and Gaussian optimization are provided in Appendix~\ref{app:implementation}.

We compare our GS-based rendering method with six baselines: the original rendering from NVIDIA Isaac for Healthcare, denoted as ``Isaac (Native)'', SimuScope~\cite{simuscope}, Cosmos-H-Surgical~\cite{cosmossurgical}, Wan~\cite{wanfun}, AnimateDiff~\cite{animatediff}, and LTX Full-control. SimuScope performs frame-wise image-to-image translation, while Cosmos, Wan, and AnimateDiff generate videos conditioned on depth. LTX Full-control uses all four conditioning modalities. All translation models except Cosmos are fine-tuned on the Cholec80 training split. For Cosmos, we use the pretrained surgical-specific checkpoint without further fine-tuning due to GPU memory constraints. Baseline implementation details are provided in Appendix~\ref{app:baselines}.

\subsubsection{Experiment 1: Realism and Consistency}

All seven methods are evaluated on the same 48 simulation trajectories generated from a single anatomical model, using identical camera poses and simulation states. The trajectories are divided into six groups, with eight trajectories per group. Five groups involve distinct gallbladder manipulation tasks with a fixed camera viewpoint, including single-instrument and bimanual manipulation, while the sixth additionally incorporates camera motion over an angular range of $16^\circ$. For consistent comparison across methods, each evaluated video consists of 49 frames at 16 FPS and a resolution of $512\times512$.

\textbf{Visual Realism.}
For comparison with the generated videos, we select 191 reference clips involving instrument-gallbladder interactions from the 10 held-out Cholec80 test surgeries using surgical phase and instrument presence annotations. Through visual screening, we verify actual interactions and exclude clips with views outside the abdominal cavity or prolonged severe discoloration or blur. All reference clips have the same frame count, frame rate, and resolution as the generated videos.

We evaluate image and video realism using Fr\'echet Inception Distance (FID)~\cite{fid}, Kernel Inception Distance (KID)~\cite{kid}, Fr\'echet Video Distance with I3D features (I3D-FVD)~\cite{fvd,i3d}, and Content-Debiased FVD (CD-FVD)~\cite{cdfvd,videomaev2}. FID, KID, and I3D-FVD are computed using all 49 frames per clip. For CD-FVD, features are extracted from four overlapping windows of 16 frames covering the entire clip and averaged to obtain a single feature representation per clip.

\textbf{Temporal and Geometric Consistency.}
Temporal consistency is evaluated using LPIPS~\cite{lpips} across all 48 pairs of consecutive frames (LPIPS-next). Short-term motion consistency is evaluated using optical flow endpoint error (EPE) between flow estimated by Dense Inverse Search (DIS)~\cite{dis} and simulator ground-truth flow, averaged with equal weights across visible tissues.

For long-term geometric motion consistency, we obtain ground-truth surface point trajectories from the simulator meshes and camera poses. Points are sampled on a 16-pixel grid in the first frame, associated with mesh triangles using barycentric coordinates, and projected onto the image plane as the meshes deform. The corresponding points are tracked in the rendered RGB videos using the pyramidal Lucas--Kanade method~\cite{pyrLK}. We compute the Percentage of Correct Keypoints (PCK), defined as the percentage of points successfully tracked within 3 pixels of their ground-truth positions, over tracking horizons of 1, 8, 16, 32, and 48 frames. Only points that remain geometrically visible throughout the tracking horizon are considered, and lost tracks are counted as incorrect predictions.

We estimate 95\% confidence intervals for visual realism and temporal and geometric consistency metrics using 1,000 paired bootstrap iterations. Real reference videos are resampled at the surgery level, while synthetic videos are resampled at the trajectory level within each of the six manipulation groups.

\subsubsection{Experiment 2: Downstream 3D Reconstruction}

To evaluate downstream 3D reconstruction, we apply COLMAP~\cite{colmap} to images generated by all seven methods along a separate closed camera trajectory with horizontal and vertical angular excursions of $\pm10^\circ$ and $\pm5^\circ$, respectively. Surgical instruments are removed and tissue geometry remains fixed throughout the trajectory. All methods use the same 48 distinct viewpoints, camera intrinsics, and reconstruction settings. None of these viewpoints are used for Gaussian optimization, and no real surgical images are used in this experiment.

We report the number of registered views and reconstructed sparse 3D points, the Chamfer distance between the reconstructed point cloud and the ground-truth surface, and the EPE between observed feature locations and their ground-truth projections (Feature EPE).

\subsubsection{Runtime Evaluation}
Runtime is evaluated separately from the two experiments. For interactive methods, FPS is computed from the response time between issuing a control command and receiving the corresponding RGB frame. For offline methods, FPS measures video generation throughput. Details of the timing protocols are provided in Appendix~\ref{app:evaluation}.

\section{Results}
\subsection{Visual Realism}
\label{sec:visual_realism}

\begin{table}[htbp]
\centering
\small
\begin{tabular}{lccccc}
\hline
\multicolumn{6}{c}{\textbf{Quantitative Results on Visual Realism and Runtime}} \\
\hline
Method & FID $\downarrow$
& KID ($\times 10^2$) $\downarrow$
& I3D-FVD $\downarrow$
& CD-FVD $\downarrow$
& FPS $\uparrow$ \\
\hline
Isaac (Native) & 317.33 & 38.29 & 7556.43 & 1194.64 & \textbf{43.429} \\
SimuScope & \textit{177.35} & 20.39 & 3564.43 & 1368.94 & 0.362 \\
Cosmos & 178.81 & \underline{15.04} & \textit{3157.86} & 990.81 & 0.062 \\
Wan & \textbf{126.84} & \textbf{8.52} & \textbf{2279.41} & \underline{874.31} & 0.187 \\
AnimateDiff & \underline{149.89} & \textit{16.08} & 3519.00 & \textit{970.78} & \textit{0.438} \\
LTX Full-control & 185.87 & 17.55 & \underline{3140.72} & \textbf{859.04} & 0.155 \\
\hline
\textbf{Ours} & 227.91 & 23.88 & 3690.31 & 1017.63 & \underline{17.572} \\
\hline
\end{tabular}
\caption{The best, second-best, and third-best results are shown in bold,
underlined, and italicized, respectively.}
\label{tab:visual_realism}
\end{table}

As shown in Table~\ref{tab:visual_realism}, our method improves all four visual realism metrics compared with the original simulator output, reducing FID, KID, and I3D-FVD by 28.2\%, 37.6\%, and 51.2\%, respectively. Our CD-FVD score remains within 18.5\% of all four video generation baselines, while our method supports online interaction at approximately 40 times the output frame rate of the fastest video generation baseline.

\begin{figure}[!ht]
    \centering
    \includegraphics[width=\linewidth]{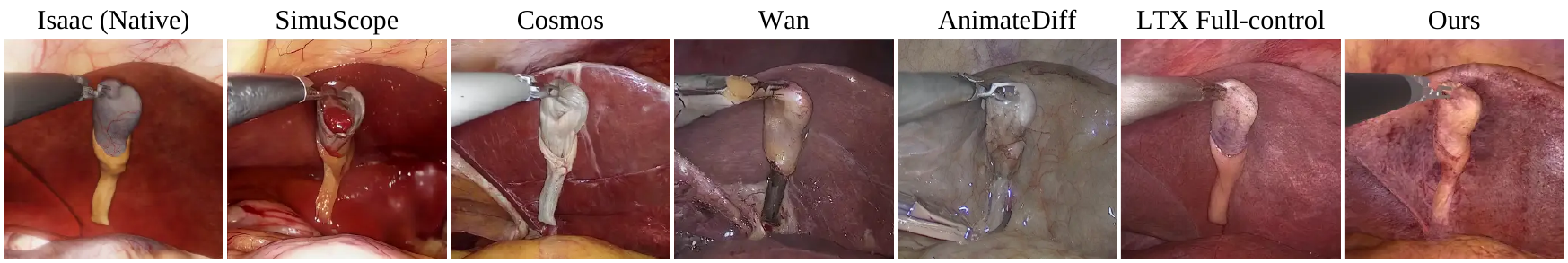}
    \caption{Qualitative comparison of methods' outputs}
    \label{fig:qualitative_comparison}
\end{figure}

Figure~\ref{fig:qualitative_comparison} shows that our method improves tissue textures and illumination effects compared with the original simulator output while preserving the anatomical structures.

\subsection{Temporal and Geometric Consistency}
\label{sec:consistency}

\begin{table}[!ht]
\centering
\caption{Quantitative comparison of temporal and geometric motion consistency. PCK@3px is reported at a tracking horizon of 48 frames. The best, second-best, and third-best results are shown in bold, underlined, and italicized, respectively.}
\label{tab:consistency}
\small
\setlength{\tabcolsep}{4pt}
\begin{tabular}{lrrr}
\hline
Method
& LPIPS-next ($\times 10^2$) $\downarrow$
& EPE (px) $\downarrow$
& PCK (\%) $\uparrow$ \\
\hline
Isaac (Native)
& \textbf{2.91}
& \underline{0.112}
& \underline{78.99} \\
SimuScope
& 10.28 & 0.822 & 6.83 \\
Cosmos
& \underline{3.19}
& \textit{0.278}
& \textit{57.35} \\
Wan
& 5.37 & 0.441 & 45.16 \\
AnimateDiff
& 25.68 & 1.601 & 0.003 \\
LTX Full-control
& 7.74 & 0.663 & 25.27 \\
Ours
& \textit{3.61}
& \textbf{0.088}
& \textbf{84.97} \\
\hline
\end{tabular}
\end{table}

As shown in Table~\ref{tab:consistency}, our method achieves the highest
long-term tracking accuracy and the lowest tissue flow EPE among all
evaluated methods, and the third-lowest LPIPS-next metric. Even compared with the original simulator output, our method improves PCK by 6.0 percentage points and reduces EPE by approximately 21\%.

\begin{figure}[!htb]
    \centering
    \includegraphics[width=0.65\linewidth]{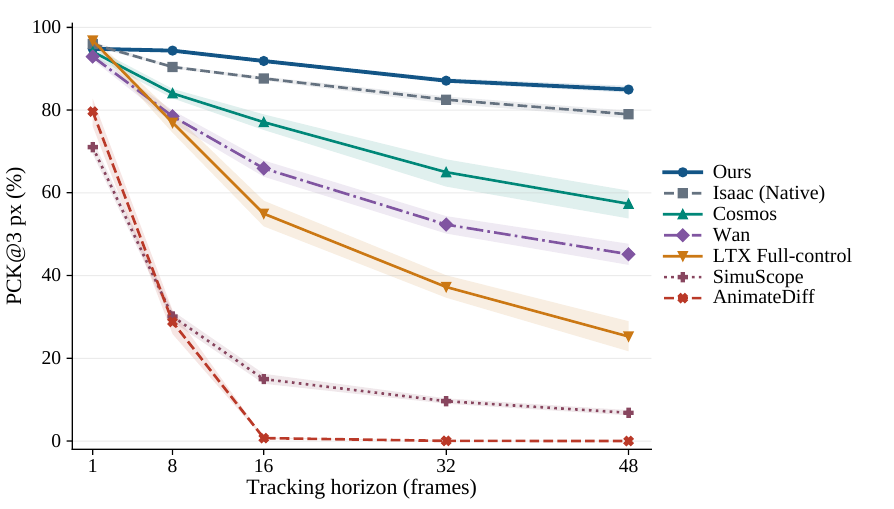}
    \caption{Long-term point tracking accuracy (PCK@3px) over different tracking horizons. Shaded regions indicate 95\% bootstrap confidence intervals.}
    \label{fig:pck_horizon}
\end{figure}

Figure~\ref{fig:pck_horizon} further shows that the advantage of our method becomes more pronounced at longer tracking horizons. Additional qualitative comparisons across frames are provided in Appendix~\ref{app:additional_results}.

\subsection{Downstream 3D Reconstruction}
\label{sec:reconstruction}

\begin{table}[!htbp]
\centering
\small
\setlength{\tabcolsep}{4pt}
\begin{tabular}{lcccc}
\hline
\multicolumn{5}{c}{\textbf{Quantitative Results on 3D Reconstruction}} \\
\hline
Method
& Registered Views $\uparrow$
& 3D Points $\uparrow$
& Chamfer (scene units) $\downarrow$
& Feature EPE (px) $\downarrow$ \\
\hline
Isaac (Native) & 48/48 & 1,528 & \textit{0.03884} & \underline{1.100} \\
SimuScope & 0/48 & 0 & -- & -- \\
Cosmos & 48/48 & 3,917 & \underline{0.02811} & \textit{1.727} \\
Wan & 48/48 & \textit{4,396} & 0.12726 & 4.028 \\
AnimateDiff & 12/48 & 370 & 0.14708 & 4.245 \\
LTX Full-control & 48/48 & \underline{9,537} & 0.64422 & 7.743 \\
\hline
\textbf{Ours} & 48/48 & \textbf{12,432} & \textbf{0.01285} & \textbf{0.676} \\
\hline
\end{tabular}
\caption{The best, second-best, and third-best results for 3D point count and geometric errors are shown in bold, underlined, and italicized, respectively. SimuScope fails to reconstruct a sparse model, while AnimateDiff registers only 12 of the 48 views.}
\label{tab:reconstruction}
\end{table}

As shown in Table~\ref{tab:reconstruction}, COLMAP successfully registers all 48 views using our rendered images and reconstructs the largest number of sparse 3D points, with the lowest Chamfer distance and feature EPE. Compared with the reconstruction from the original simulator output, the reconstruction from our images contains approximately 8.1 times as many 3D points and has a 66.9\% lower Chamfer distance. The reconstructed sparse point clouds are visualized in Figure~\ref{fig:colmap_qualitative}.

\section{Discussion}
\label{sec:discussion}

Unlike direct image and video translation, our framework maintains a persistent Gaussian representation that preserves tissue appearance during deformation and camera motion. As shown in Figure~\ref{fig:pck_horizon}, this substantially improves motion consistency compared with video diffusion methods, which is particularly important for 3D perception, reconstruction, and general robotic learning. 

Interestingly, our method also achieves better long-term point tracking accuracy and lower optical flow EPE than the original simulator output. One possible explanation is that the realistic tissue textures introduced by our method provide more distinguishable visual features for point tracking and optical flow estimation. This suggests that appearance enhancement can improve not only visual realism but also the observability of simulated tissue motion.

While our method does not achieve the best visual realism scores, it substantially improves temporal and geometric consistency and enables real-time interaction. The remaining gap in visual realism could be reduced through better Gaussian rendering. More advanced video generation models can also be incorporated into our framework to improve visual realism without altering the underlying Gaussian optimization and interactive rendering.

Among the diffusion methods, Wan achieves the best scores on three of the four realism metrics. However, distribution-based metrics such as FID and KID do not directly measure anatomical fidelity. As shown in Figure~\ref{fig:qualitative_comparison}, the depth-conditioned Wan model generates a cystic duct resembling a metallic surgical instrument, whereas LTX Full-control better preserves tissue identity and anatomical structures. Such semantic inconsistencies can introduce incorrect material properties during Gaussian optimization. We therefore selected LTX Full-control for scene appearance initialization in this work. 

Overall, our real-time rendering could provide improved visual observations for closed-loop robotic interaction and surgeon training. Importantly, we initialize scene appearance only once per anatomical scene, allowing repeated generation of realistic observations with geometric ground truth. This addresses the need for accessible and scalable training data and interactive simulation in surgical robotics.

\paragraph{Limitations and Future Work.}
Our evaluation is limited to a single anatomical model, with downstream evaluation restricted to offline 3D reconstruction. The benefits of real-time rendering for robotic learning remain to be evaluated. Future work will focus on improving video generation and physically based rendering, extending the framework to additional anatomies and surgical tasks such as incision, and evaluating the generated data for training perception models and autonomous surgical agents.

\section{Conclusion}
\label{sec:conclusion}

In this work, we developed LapDiGS, a sim-to-real framework for realistic and real-time interactive surgical simulation. Our method reduces the visual domain gap, improves temporal and geometric motion consistency, and supports more accurate downstream 3D reconstruction. By combining realistic visual observations with geometric ground truth and real-time interaction, our framework addresses key data and simulation needs for robotic learning and surgeon training. 

\clearpage

\bibliography{references}

\clearpage
\appendix
\section{Implementation Details}
\label{app:implementation}

\subsection{Surgical Simulation}
\label{app:simulation}

The physics simulation runs at 30 Hz with 12 substeps and 12 solver iterations using the Warp XPBD solver. Respiratory motion is introduced by periodically displacing the attachment targets of 391 liver support particles, with a period of 5 seconds and a peak displacement of 0.032 in simulator units. The abdominal wall remains static.

We use a perspective camera with a horizontal and vertical field of view of $60^\circ$. At a resolution of $512\times512$, the camera intrinsics are $f_x=f_y=443.405$ and $c_x=c_y=255.5$ pixels.

\subsection{Video Diffusion Training}
\label{app:video_training}

\paragraph{Training Data.}
The Cholec80 training, validation, and test splits contain 2,068, 322, and 348 video clips, respectively. Each clip consists of 49 frames sampled at 16 FPS. The frames are center-cropped and resized to $512\times512$ using Lanczos interpolation. For segmentation control training, we use 122 annotated video windows from 10 surgeries belonging to the Cholec80 training split.

\paragraph{LoRA Fine-tuning.}
We fine-tune LTX-2.3-22B-dev using LoRA with a rank and alpha of 32. LoRA is applied to the attention and feedforward projections. Training uses the AdamW optimizer with a learning rate of $1\times10^{-4}$, a linear learning rate schedule, and a batch size of 1. We use BF16 precision with an INT8 quantized backbone. The LoRA weights obtained after 8,250 training steps are merged into the backbone.

\paragraph{Control Section Training.}
The control residuals are injected into backbone layers 0, 12, 24, and 36. The depth, edge, and optical flow sections are jointly trained for 3,940 steps on the 2,068 Cholec80 training clips. The segmentation section is independently trained for 2,440 steps over 20 epochs. Both configurations use AdamW with a learning rate of $2\times10^{-5}$, 100 warm-up steps, a weight decay of 0.01, and a gradient clipping norm of 1. Training uses BF16 computation with FP32 master weights and optimizer states.

\paragraph{Conditioning Preprocessing.}
Depth maps for real training videos are estimated using Video Depth Anything (VDA)~\cite{vda}. Edge maps and optical flow are extracted using HED and RAFT, respectively. Optical flow is represented by signed horizontal and vertical displacements with validity masks obtained through forward and backward consistency checks. Valid flow vectors are spatially pooled by a factor of 32, and eight consecutive flow fields are averaged for each subsequent temporal latent. Flow values are clipped to $[-64,64]$ pixels and divided by 8. The first temporal latent is assigned zero flow. Segmentation control training uses manual annotations from CholecSeg8k.

\paragraph{Training Objectives.}
The video model is trained using flow matching. Given a clean video latent $z$ and Gaussian noise $\epsilon$, the noisy latent and target velocity are defined as
\begin{equation}
    z_\sigma = (1-\sigma)z + \sigma\epsilon,
    \qquad
    v^* = \epsilon-z,
\end{equation}
where $\sigma$ denotes the noise level. Let $e=v_\theta-v^*$ denote the velocity prediction error.

For joint training of the depth, edge, and optical flow sections, the objective is
\begin{equation}
    \mathcal{L}_{\mathrm{DEF}}
    =
    \mathcal{L}_{\mathrm{FM}}
    + 0.1\mathcal{L}_{\mathrm{temp}}
    + 0.02 I_{\mathrm{aux}}\mathcal{L}_{\mathrm{flow}},
\end{equation}
where
\begin{align}
    \mathcal{L}_{\mathrm{FM}}
    &=
    \frac{\sum_{t,j}w_{t,j}\|e_{t,j}\|_2^2}
    {C\sum_{t,j}w_{t,j}},\\
    \mathcal{L}_{\mathrm{temp}}
    &=
    \frac{\sum_{t,j}w'_{t,j}
    \|e_{t,j}-e_{t-1,j}\|_2^2}
    {C\sum_{t,j}w'_{t,j}},
\end{align}
where $t$ and $j$ index temporal and spatial tokens, respectively,
$C=128$ is the latent channel dimension, $w$ denotes the token
importance weights, and
$w'_{t,j}=(w_{t,j}+w_{t-1,j})/2$.

The optical flow loss compares RAFT flow estimated from the decoded prediction with the target flow:
\begin{equation}
    \mathcal{L}_{\mathrm{flow}}
    =
    \frac{1}{|\Omega|}
    \sum_{p\in\Omega}
    \sqrt{\|\hat{f}_p-f_p\|_2^2+0.01^2},
\end{equation}
where $\Omega$ denotes valid flow correspondences.
The auxiliary flow loss is enabled every four training samples,
as indicated by $I_{\mathrm{aux}}$.

For independent segmentation control training, the objective is
\begin{equation}
    \mathcal{L}_{\mathrm{Seg}}
    =
    \operatorname{mean}(e^2)
    + I_{\mathrm{aux}}\lambda_{\mathrm{seg}}(s)
    \mathcal{L}_{\mathrm{CE}},
\end{equation}
where $\mathcal{L}_{\mathrm{CE}}$ is the semantic cross-entropy
loss computed using a frozen segmentation network and ground-truth
semantic labels. The segmentation loss weight increases linearly
during the first 100 training steps:
\begin{equation}
    \lambda_{\mathrm{seg}}(s)
    = 0.5\min\left(\frac{s}{100},1\right),
\end{equation}
where $s$ denotes the training step.

\subsection{Video Generation}
\label{app:video_generation}

During inference, the conditioning weights for depth, edge, optical flow, and semantic segmentation are set to 1.25, 0.35, 0.15, and 0.50, respectively. Video generation is performed using 30 denoising steps with a classifier-free guidance scale of 1. The text prompt is fixed to ``cholecstyle, realistic laparoscopic surgical view.'' Simulator depth maps are converted to inverse depth and normalized using the 2nd and 98th percentiles across the entire camera exploration trajectory.

For scene appearance initialization, we generate 14 consecutive video clips with tissue geometry fixed and surgical instruments removed. The first clip is generated without a reference image, while each subsequent clip uses the last frame of the preceding clip as its first-frame condition. After removing duplicated frames at clip boundaries, we obtain 673 unique RGB observations, of which 588 are used for Gaussian optimization and 85 are reserved for evaluation.

\subsection{Gaussian Optimization}
\label{app:gaussian_optimization}

\paragraph{Mesh Binding.}
We initialize three Gaussians per mesh triangle at barycentric coordinates given by the three permutations of $(0.5,0.25,0.25)$. The four tissue representations contain 8,531,604 Gaussians in total. The mesh topology and number of Gaussians remain fixed during the main optimization.

Given the vertices $\mathbf{p}_0$, $\mathbf{p}_1$, and $\mathbf{p}_2$ of a mesh triangle, we define its centroid $\mathbf{c}$ and local coordinate frame $\mathbf{B}$ as
\begin{align}
    \mathbf{c} &= (\mathbf{p}_0+\mathbf{p}_1+\mathbf{p}_2)/3,\\
    \mathbf{B} &= [\mathbf{n},\mathbf{u},\mathbf{n}\times\mathbf{u}],
\end{align}
where $\mathbf{n}$ is the triangle normal and $\mathbf{u}$ is the normalized direction from $\mathbf{p}_1$ to $\mathbf{p}_0$. The triangle scale vector is defined as
\begin{equation}
    \mathbf{k}=h\left[(a+b)/2,a,b\right]^\top,
\end{equation}
where $a=\|\mathbf{p}_0-\mathbf{p}_1\|_2$, $b$ is the mean length of the other two edges, and $h=10$.

For each Gaussian, the world-space position, rotation, and scale are computed from its local parameters $\mathbf{x}$, $\mathbf{q}$, and $\boldsymbol{\ell}$ as
\begin{align}
    \boldsymbol{\mu} &= \mathbf{c}+\mathbf{k}\odot(\mathbf{B}\mathbf{x}),\\
    \mathbf{R} &= \mathbf{B}R(\hat{\mathbf{q}}),\\
    \mathbf{s} &= \mathbf{k}\odot\exp(\boldsymbol{\ell}),
\end{align}
where $\odot$ denotes element-wise multiplication and $R(\hat{\mathbf{q}})$ is the rotation matrix of the normalized local quaternion. The Gaussian covariance is given by
\begin{equation}
    \boldsymbol{\Sigma}
    =\mathbf{R}\operatorname{diag}(\mathbf{s}^2)\mathbf{R}^{\top}.
\end{equation}

\paragraph{Material and Illumination Model.}
Following PR-ENDO~\cite{prendo}, we use a diffuse MLP with three hidden layers of 128 channels and ReLU activations for each tissue. The input consists of the albedo $\mathbf{A}$, normalized light distance $d$, surface normal $\mathbf{N}$, light direction $\mathbf{L}$, and $\mathbf{N}\cdot\mathbf{L}$. The MLP outputs a three-channel diffuse response $\mathbf{m}$.

The distance-dependent illumination factor is
\begin{equation}
    C=I\frac{\max(\mathbf{N}\cdot\mathbf{L},0)}
    {1+kd^p},
\end{equation}
where the light intensity $I$ and attenuation parameters $k$ and $p$ are learnable positive scalars shared across tissues. The rendered color is the sum of the diffuse and specular components,
\begin{align}
    \mathbf{C}_{\mathrm{diff}}
    &=C(1-F)(\mathbf{A}\odot\mathbf{m})/3.14,\\
    \mathbf{C}_{\mathrm{spec}}
    &=C\frac{D_{\mathrm{GGX}}G_{\mathrm{Smith}}F}
    {4(\mathbf{N}\cdot\mathbf{V})(\mathbf{N}\cdot\mathbf{L})},
\end{align}
where $\mathbf{V}$ is the viewing direction, $F$ is the Schlick Fresnel term, $D_{\mathrm{GGX}}$ is the GGX normal distribution function, and $G_{\mathrm{Smith}}$ is the Smith geometry term. Numerical safeguards are applied to the denominator. Gamma correction is applied before alpha compositing.

\paragraph{Optimization Objective.}
The four tissue representations are jointly optimized for 30,000 steps using four NVIDIA RTX A6000 GPUs, with one GPU assigned to each tissue. The optimization objective is
\begin{align}
    \mathcal{L}_{\mathrm{GS}}
    ={}&0.8\mathcal{L}_{1}
    +0.2\mathcal{L}_{\mathrm{SSIM}}
    +0.2\mathcal{L}_{\mathrm{depth}}
    +0.1\mathcal{L}_{\mathrm{mask}}
    +0.1\mathcal{L}_{\mathrm{normal}}\\
    &+0.01\lambda(t)\mathcal{L}_{\mathrm{diffuse}}
    +\mathcal{L}_{\mathrm{tissue}}
    +0.4\mathcal{L}_{\mathrm{boundaryRGB}}
    +0.4\mathcal{L}_{\mathrm{boundaryOpacity}},
\end{align}
where $\mathcal{L}_{\mathrm{SSIM}}=1-\mathrm{SSIM}$. Depth supervision uses the Huber loss with $\delta=0.2$, and mask supervision uses binary cross-entropy. The normal and diffuse regularization terms are
\begin{align}
    \mathcal{L}_{\mathrm{normal}}
    &=\operatorname{mean}(1-|\mathbf{N}\cdot\mathbf{N}_{\mathrm{ref}}|),\\
    \mathcal{L}_{\mathrm{diffuse}}
    &=\operatorname{mean}(\|\mathbf{m}-\mathbf{1}\|_2^2).
\end{align}
The diffuse regularization weight remains constant for the first 1,000 steps and decreases linearly to zero at 20,000 steps. The tissue consistency loss penalizes the variance of albedo, roughness, and Fresnel parameters within each tissue. Boundary losses supervise the RGB and opacity of composited tissue representations near semantic boundaries.

\paragraph{Occluded Surface Appearance.}
For the two additional clips of 49 frames described in Section~\ref{sec:illumination}, the generated observations are registered to the liver surface using triangle indices and barycentric coordinates. We optimize local albedo and normal offsets for 110 steps using Adam, with learning rates of 0.035 and 0.018, respectively, while reusing the optimized liver diffuse MLP and shared illumination parameters.

\subsection{Interactive Rendering}
\label{app:rendering}

During rendering, the local Gaussian parameters and material properties remain fixed, while the world coordinates and covariance matrices are updated according to the current mesh geometry. Visibility filtering is performed before evaluating the diffuse and specular components. Occlusion between tissues and surgical instruments is resolved using ray intersections with the simulator meshes.

\section{Baseline Implementation Details}
\label{app:baselines}

\paragraph{Isaac (Native).}
We use the native materials and rendering pipeline of NVIDIA Isaac for Healthcare with the same simulation states and camera parameters as the other methods.

\paragraph{SimuScope.}
We use Stable Diffusion v1.5 with frozen backbone and ControlNet weights. Two LoRAs are trained separately using 90 liver images and 72 gallbladder images from the Cholec80 training split. The LoRA ranks are 128 and 8, with 9,720 and 5,760 training steps, respectively. Both use an alpha of 1 and the Adafactor optimizer with a learning rate of 0.0012. During inference, each native simulator frame is translated independently using HED, MiDaS depth, and reference conditioning with weights of 0.45, 0.65, and 0.65, respectively. Both LoRA weights are set to 0.45. We use 20 denoising steps, a CFG scale of 7, and a denoising strength of 0.65.

\paragraph{Cosmos.}
We use the pretrained Cosmos-H-Surgical checkpoint (v0.3.1) without additional fine-tuning. Video generation follows the official surgical depth conditioning configuration with 50 denoising steps, a guidance scale of 1.5, and a control guidance scale of 1. The generated videos have a resolution of $640\times640$ and are resized to $512\times512$ for evaluation.

\paragraph{Wan.}
We fine-tune Wan2.1-Fun-V1.1-1.3B-Control on the same 2,068 Cholec80 training clips using depth maps estimated by VDA. The diffusion transformer is trained for 3,000 steps with AdamW, a learning rate of $2\times10^{-5}$, and a conditioning dropout probability of 0.1, while the VAE and text encoder remain frozen. During inference, we use simulator ground-truth depth, 25 denoising steps, and a CFG scale of 4.5.

\paragraph{AnimateDiff.}
We use Stable Diffusion v1.5 with the AnimateDiff v1.5.2 motion adapter and a pretrained depth ControlNet. The spatial attention LoRA and motion modules are jointly fine-tuned on the same 2,068 Cholec80 training clips, using 16 consecutive frames per training sample. Training is performed for 3,000 steps with learning rates of $1\times10^{-4}$ and $1\times10^{-5}$ for the LoRA and motion modules, respectively. The LoRA rank and alpha are both set to 8. The depth ControlNet remains frozen. During inference, we use 25 DDIM denoising steps and a CFG scale of 7.5. To generate 49 frames, we use overlapping 16-frame temporal windows and average the noise predictions in overlapping regions at each denoising step.

\paragraph{LTX Full-control.}
We use the same trained model and inference settings described in Appendix~\ref{app:video_training} and Appendix~\ref{app:video_generation}. Each evaluation trajectory is generated independently without first-frame conditioning, and the generated RGB frames are directly used for evaluation.

\newpage

\section{Additional Evaluation Details}
\label{app:evaluation}

\subsection{Evaluation Trajectories}
\label{app:trajectories}

The six manipulation groups include oblique pulling at the gallbladder fundus, outward pulling and lateral sweeping at the gallbladder body, pulling at the lower gallbladder body, bimanual manipulation, and manipulation with camera motion. For the five groups with fixed camera viewpoints, variations in pulling direction, displacement magnitude, and grasping and releasing times are introduced.

The 191 real reference clips include 129 clips from the Calot triangle dissection phase and 62 clips from the gallbladder dissection phase.

\subsection{Evaluation Protocols}
\label{app:metrics}

\paragraph{Visual Realism.}
FID and KID are computed using 2048-dimensional Inception-v3 features. I3D-FVD uses 400-dimensional I3D features, while CD-FVD uses 1408-dimensional features extracted by VideoMAEv2 ViT-g. The four windows for CD-FVD cover frames 0--15, 11--26, 22--37, and 33--48. The same evaluation protocol is applied to real and generated videos.

\paragraph{Temporal and Geometric Consistency.}
LPIPS-next is computed using the VGG16 backbone on full RGB frames. For optical flow estimation, DIS uses a patch size of 8, a patch stride of 3, 25 gradient descent iterations, and 5 variational refinement iterations.

For point tracking, the pyramidal Lucas-Kanade tracker uses a window size of $21\times21$, a maximum pyramid level of 3, and a forward-backward consistency threshold of 1.5 pixels. Tracking accuracy is first computed for each trajectory and then averaged across trajectories.

\paragraph{Confidence Intervals.}
For bootstrap resampling, synthetic trajectories are sampled with replacement within each manipulation group. Real reference videos are resampled at the surgery level, retaining all reference clips from each sampled surgery. The same resampling indices are used across methods for paired comparisons.

\begin{table}[!htbp]
\centering
\small
\setlength{\tabcolsep}{4pt}
\begin{tabular}{lcccc}
\hline
Method & FID & KID ($\times 10^2$) & I3D-FVD & CD-FVD \\
\hline
Isaac (Native) & [305.84, 350.97] & [35.54, 44.55] & [6690.92, 8788.52] & [1148.22, 1291.16] \\
SimuScope & [177.48, 207.62] & [18.93, 23.85] & [3478.94, 4255.22] & [1343.55, 1448.88] \\
Cosmos & [186.52, 213.68] & [14.27, 18.85] & [3044.48, 4139.44] & [965.81, 1084.64] \\
Wan & [136.30, 157.95] & [8.21, 11.09] & [2301.52, 2921.73] & [864.15, 964.71] \\
AnimateDiff & [156.22, 184.49] & [15.06, 19.10] & [3331.17, 4298.47] & [966.27, 1063.84] \\
LTX Full-control & [191.60, 215.91] & [16.68, 21.13] & [2938.46, 4074.93] & [840.63, 960.83] \\
Ours & [225.09, 249.85] & [22.81, 27.68] & [3439.12, 4240.42] & [992.27, 1090.49] \\
\hline
$\Delta$ (Ours $-$ Isaac) & [-104.44, -76.98] & [-17.06, -12.42] & [-4659.17, -3098.73] & [-201.60, -150.54] \\
\hline
\hline
\end{tabular}
\caption{95\% percentile bootstrap confidence intervals for visual realism metrics. The last row reports confidence intervals for the paired differences between our method and Isaac (Native).}
\label{tab:realism_ci}
\end{table}

\subsection{Runtime Evaluation}
\label{app:runtime}

All runtime measurements in Table~\ref{tab:visual_realism} are conducted on a single NVIDIA RTX A6000 GPU. Interactive performance is measured from the issuance of a control command to the receipt of the corresponding RGB frame on the host. Our framework is evaluated on the same three manipulation trajectories for both GPU configurations, with 177 timed actions per trajectory after three warm-up actions. FPS is computed as the reciprocal of the mean response time. Our framework achieves average response times of 56.91 ms and 33.02 ms using one and four GPUs, respectively.

For Cosmos, Wan, and LTX Full-control, offline generation time includes model loading, conditioning preparation, video generation, and output encoding. For AnimateDiff, model loading, conditioning preparation, and output encoding are excluded from the measured generation time.

\subsection{COLMAP Reconstruction}
\label{app:colmap}

We use COLMAP 3.12.6 with SIFT feature extraction, exhaustive matching, and incremental structure from motion. Tissue geometry remains fixed throughout the camera exploration trajectory, and respiratory motion is disabled. Camera extrinsics and sparse point clouds are independently estimated for each method using known and fixed camera intrinsics.

The reconstructed camera centers are aligned to the ground-truth camera centers using a global similarity transformation, which is also applied to the reconstructed point cloud. The ground-truth surface points are obtained by back-projecting the simulator depth maps from all 48 viewpoints at a spatial sampling interval of 4 pixels, followed by voxel downsampling with a voxel size of 0.002 in simulator units.

Given the aligned reconstructed point cloud $P$ and the ground-truth surface point cloud $Q$, the symmetric Chamfer distance is computed as
\begin{equation}
    \mathrm{CD}(P,Q)
    =
    \frac{1}{2}
    \left(
    \frac{1}{|P|}\sum_{p\in P}\min_{q\in Q}\|p-q\|_2
    +
    \frac{1}{|Q|}\sum_{q\in Q}\min_{p\in P}\|q-p\|_2
    \right).
\end{equation}

For feature track EPE, the first observation of each reconstructed SIFT track is back-projected using the simulator depth map. The resulting surface point is projected into subsequent ground-truth camera views, and its distance to the corresponding SIFT observations is measured in pixels. Only valid and geometrically visible correspondences are considered.

For methods producing multiple disconnected reconstructions, we evaluate the model with the largest number of registered views. If no valid reconstruction is obtained, geometric errors are not reported.

\section{Additional Results}
\label{app:additional_results}

\subsection{Temporal Qualitative Comparison}

\begin{figure}[H]
    \centering
    \includegraphics[width=0.95\linewidth]{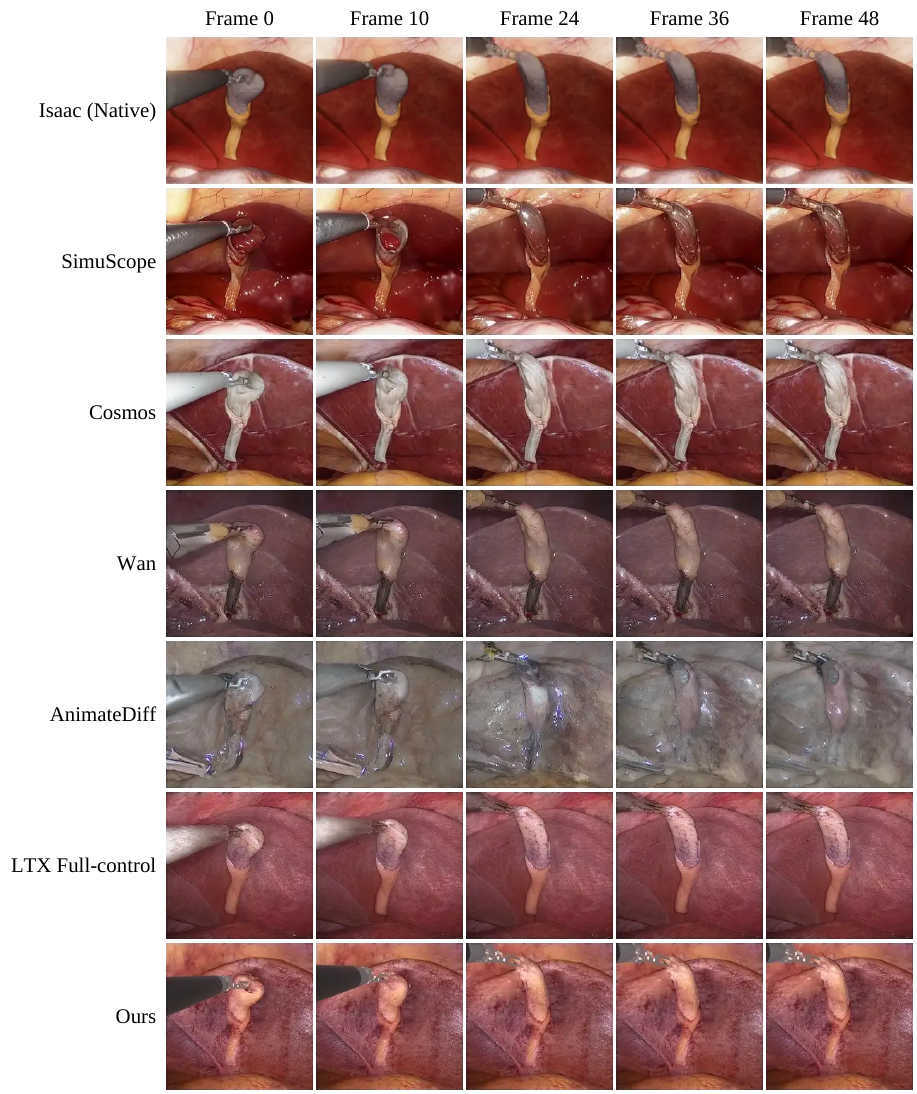}
    \caption{Qualitative comparison of seven methods at frames
    0, 10, 24, 36, and 48 along the same simulation trajectory.}
    \label{fig:temporal_qualitative}
\end{figure}

\subsection{3D Reconstruction Visualization}

\begin{figure}[H]
    \centering
    \includegraphics[width=\linewidth]{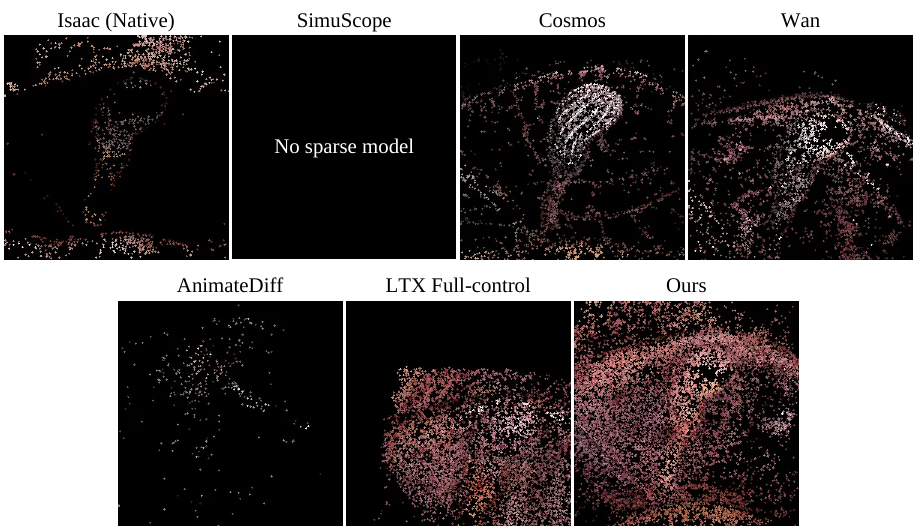}
    \caption{Sparse point clouds reconstructed using COLMAP,
    aligned to the simulator coordinate system and visualized
    from the same camera viewpoint. SimuScope fails to
    reconstruct a sparse model.}
    \label{fig:colmap_qualitative}
\end{figure}

\end{document}